\documentclass[10pt,conference]{IEEEtran}
\IEEEoverridecommandlockouts
\usepackage{todonotes}

\usepackage{cite}
\usepackage{amsmath,amssymb,amsfonts}
\usepackage{algorithmic}
\usepackage{algorithm}
\usepackage{graphicx}
\usepackage{ifthen}
\usepackage{xcolor}
\usepackage{array}
\usepackage{booktabs}
\usepackage{multirow}
\usepackage{enumitem}
\usepackage{xspace}
\usepackage{balance}
\usepackage{tikz}
\usetikzlibrary{arrows.meta,positioning,calc,shapes.geometric,shapes.symbols,%
                decorations.pathreplacing,patterns,fit,backgrounds}
\usepackage{pgfplots}
\pgfplotsset{compat=1.16}
\usepackage{framed}
\definecolor{shadecolor}{gray}{0.94}
\usepackage[hidelinks]{hyperref}

\usepackage{soul}
\sethlcolor{yellow}

\graphicspath{{figures/}}

\def\OBSTOTAL{548{,}439}

\def\OBSINFO{397{,}551}

\def\PCTNOTREAD{27.5}
\def\NEMEDALL{0.754}
\def\NEMEDSCR{0.697}

\def\NEFRACGTONE{18.6}
\def\NEFRACGTETHREE{9.9}
\def\NEFRACGTESIX{9.4}

\def\NABL{6}
\def\ABLFULLMAE{5.2}
\def\ABLMAX{35}

\definecolor{artStage}{gray}{0.97}
\definecolor{transformStage}{gray}{0.87}
\definecolor{cpStage}{gray}{0.76}
\definecolor{qeStage}{gray}{0.76}
\definecolor{seStage}{gray}{0.55}
\definecolor{ltStage}{gray}{0.55}
\definecolor{accBand}{gray}{0.955}
\definecolor{thrBand}{gray}{0.925}

\newif\ifanon
\anonfalse

\ifanon
  \newcommand{\company}{a large technology company\xspace}
  
  \newcommand{\sys}{the evaluation platform\xspace}

  \newcommand{\priorstudy}{a prior industrial study\xspace}

\else
  \newcommand{\company}{Meta Inc.\xspace}
  
  \newcommand{\sys}{an internal evaluation platform\xspace}

  \newcommand{\priorstudy}{a prior industrial study\xspace}      
\fi

\newcommand{\NE}{\textrm{NE}\xspace}

\newcommand{\CP}{\textrm{CP}\xspace}
\newcommand{\SE}{\textrm{SE}\xspace}
\newcommand{\QE}{\textrm{QE}\xspace}
\newcommand{\LT}{\textrm{LT}\xspace}
\newcommand{\Ahat}{\hat{A}_{12}}

\newsavebox{\findingbox}
\newcommand{\finding}[2]{%
  \par\smallskip
  \begin{snugshade}%
    \noindent\textbf{#1:} #2%
  \end{snugshade}%
  \par\smallskip}

\soulregister{\NE}{0}
\soulregister{\CP}{0}
\soulregister{\SE}{0}
\soulregister{\QE}{0}
\soulregister{\LT}{0}
\soulregister{\sys}{0}
\soulregister{\company}{0}
\soulregister{\priorstudy}{0}
\soulregister{\cite}{1}
\soulregister{\emph}{1}
\soulregister{\textbf}{1}
\soulregister{\textit}{1}
\renewcommand{\hl}[1]{#1}

\begin{document}

\title{Change Impact Analysis for\\ Machine Learning Models at Scale}

\ifanon
  \author{\IEEEauthorblockN{Anonymous Author(s)}
  \IEEEauthorblockA{Affiliation withheld for double-blind review\\
  Email withheld for double-blind review}}
\else
  \author{\IEEEauthorblockN{Amr S. Abdelfattah\IEEEauthorrefmark{1},
  Indu Mohanan\IEEEauthorrefmark{1},
  Chinnappa Pattada\IEEEauthorrefmark{1},
  Vertika Vaid\IEEEauthorrefmark{1},
  Nakul Tirumalai\IEEEauthorrefmark{1},
  Eric Sung\IEEEauthorrefmark{1}}
  \IEEEauthorblockA{\IEEEauthorrefmark{1}\company\\
  \{amrs, imohanan, chinnappa, vertikavaid, nakult, ericsung\}@meta.com}}
\fi


\maketitle

\begin{abstract}
A change to a machine learning model is often assessed by measuring the model before and after the change and treating the difference as its impact. However, the measured difference can also depend on how the evaluation is configured, making it unclear which factors should be controlled or considered when assessing change impact. This creates a fundamental attribution problem: a measured difference may reflect the model change, the measurement configuration, or both.
We present a framework for change impact analysis that identifies the factors affecting an assessment, how they interact, and which must be controlled to attribute an observed change to the model. We instantiate it and study two complementary dimensions of impact: the \emph{accuracy} of a packaged model and the \emph{throughput} it sustains, using large-scale serving-evaluation and load-test data. Our results show that evaluation configuration can have effects comparable to or larger than model changes themselves. They also show that accuracy and throughput capture distinct dimensions of impact and cannot serve as proxies for one another, so evaluating only one can miss real effects of a change. These findings establish change impact analysis as a measurement problem requiring explicit consideration of evaluation factors, controlled comparisons, and complementary impact dimensions.

\end{abstract}


\section{Introduction}\label{sec:intro}



A deployed machine learning model changes through retraining, serving-artifact packaging, and routing reconfiguration, each requiring impact assessment before release. Two often-overlooked factors complicate this assessment. First, the served model may differ from the trained model because packaging can redistribute layers, quantize or sparsify parameters, and optimize computation graphs for accelerators, potentially changing accuracy~\cite{jacob2018quantization,gholami2021quantsurvey}. Second, serving introduces demand-driven workloads, shared accelerators, and latency constraints absent from training evaluation. Thus, training accuracy misses packaging effects, and sustainable throughput requires deployment-like conditions.

In the industry, ML evaluation platforms addresse both gaps by running the actual inference server and evaluating packaged models under serving conditions continuously before release. However, measurement configuration can outweigh the effect under study, making controlled comparisons essential~\cite{mytkowicz2009wrongdata,georges2007rigorous,laaber2019microbenchmark,pham2020variance,tene2015coordinated}. Existing ML testing addresses behavioral, differential, and metamorphic testing~\cite{zhang2022mltesting,humbatova2020taxonomy,pham2019cradle,chen2018metamorphic}, while deployment research focuses on data validation, training--serving skew, drift, and monitoring~\cite{baylor2017tfx,breck2019datavalidation,gama2014drift,klaise2020monitoring}. Yet, neither establishes which evaluation factors must be controlled to attribute observed changes to a packaged serving artifact. This paper addresses that gap.

\noindent\textbf{Problem Statement.}\label{sec:intro:problem}
The central problem is that evaluation results can reflect measurement conditions rather than changes in the model. For both accuracy and throughput, changing evaluation conditions can produce larger metric differences than changing the model itself. Because evaluation records do not distinguish these sources of variation, it is difficult to determine whether an observed difference reflects a genuine regression or measurement noise.

This ambiguity complicates release decisions because observed metric differences may reflect evaluation conditions rather than actual model changes. Without separating these sources of variation, teams may mistake measurement noise for a regression or overlook a genuine one. A misleading throughput result can allow a model to be released without sufficient serving capacity, causing a service-level objective (SLO) violation when traffic exceeds what the deployment can sustain. Similarly, misleading accuracy results can conceal model degradation. Our results later quantify this problem, showing a median accuracy difference of 3.49\% when only the evaluation-data window changes, compared with 1.23\% for trained-model refreshes and 0.112\% for repeated evaluations without changes, across 1{,}484 model pairs for the evaluation-window comparison.

\noindent\textbf{Objective}\label{sec:intro:objective}
This paper introduces a \emph{Change Impact Analysis (CIA) framework} for determining whether a change to a deployed machine learning model has a measurable impact on its accuracy and throughput. The framework addresses a fundamental challenge in interpreting evaluation results, such that a measured difference is meaningful only when it can be distinguished from invalid observations, evaluation mismatches, and inherent measurement variation.

The framework therefore evaluates every observed change through three conditions. The observation must be \hl{\emph{admissible}}, meaning that the evaluation produces valid and informative evidence. The difference must be \hl{\emph{attributable}}, meaning that the compared evaluations measure the same underlying behavior and differ only in the intended change. Finally, the difference must be \hl{\emph{material}}, meaning that it exceeds the variation expected when the model is unchanged. The framework applies these conditions to two complementary factors: \hl{\emph{accuracy}}, the per-task quality the packaged model achieves, and \hl{\emph{throughput}}, the highest request rate it sustains while the serving stack remains healthy. We operationalize this framework through a systematic process connecting serving evaluation and load testing, and empirically characterize measurement variation in both factors. \hl{Our claimed contribution is this empirical characterization and the principles drawn from it, together with the framework that organises them. We do not validate the framework end to end: we do not show that applying it changes release decisions, which remains future work. "Scale" here refers to the size of the corpora analysed, not to a claim about scaling the analysis itself.}

The analysis shows how evaluation-data variation can exceed model-change effects for accuracy and corroborates the corresponding finding for throughput. We also examine whether the two factors move together closely enough for one to serve as a proxy for the other. The first captures model quality and the second captures serving behavior, and we use these two terms throughout.

\noindent\textbf{Paper Organization}\label{sec:intro:roadmap}
Section~\ref{sec:lifecycle} identifies where changes enter the deployment lifecycle and where their impact can be measured. Section~\ref{sec:framework} presents the framework, Section~\ref{sec:design} the study design, and Sections~\ref{sec:accuracy} and~\ref{sec:throughput} evaluate the two factors. Section~\ref{sec:joint} analyzes them jointly on the same subject. Section~\ref{sec:discussion} discusses key lessons and threats to validity, and Section~\ref{sec:conclusion} concludes.

\section{Change Impact in the Model Lifecycle}\label{sec:lifecycle}

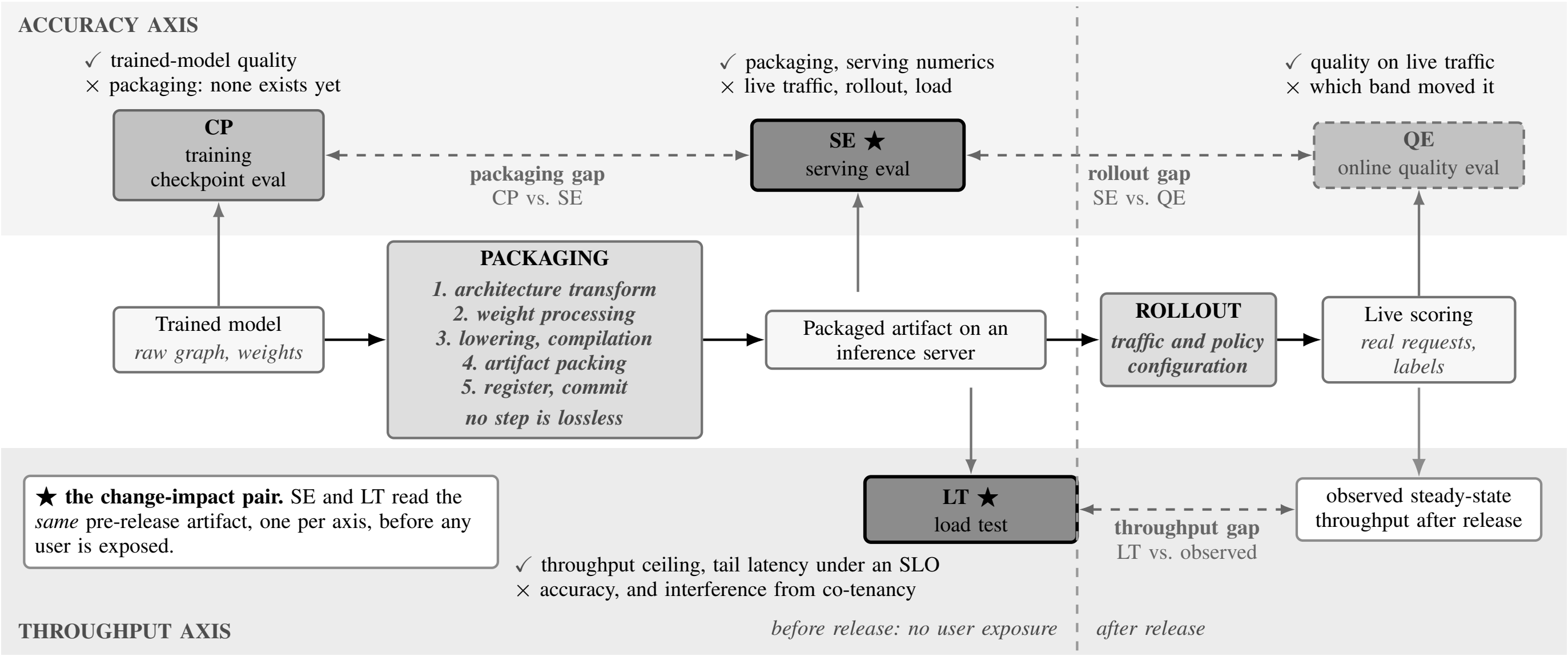
\begin{figure*}[t]
\centering
\def\figsub#1{{\itshape\color{black!72}#1}}
\def\figpair{{\footnotesize$\bigstar$}}
\resizebox{\linewidth}{!}{%
\begin{tikzpicture}[
  font=\scriptsize,
  art/.style     ={draw=black!55, thick, rounded corners=2pt, align=center,
                   fill=artStage, inner sep=3pt},
  band/.style    ={draw=black!55, thick, rounded corners=2pt, align=center,
                   fill=transformStage, inner sep=3pt},
  acc/.style     ={draw=black!60, thick, rounded corners=2pt, align=center,
                   fill=cpStage, font=\scriptsize\bfseries, inner sep=3pt},
  accout/.style  ={draw=black!55, thick, densely dashed, rounded corners=2pt,
                   align=center, fill=qeStage, text=black!70,
                   font=\scriptsize\bfseries, inner sep=3pt},
  keypair/.style ={draw=black, line width=1.1pt, rounded corners=2pt,
                   align=center, font=\scriptsize\bfseries, inner sep=3.4pt},
  accpair/.style ={keypair, fill=seStage},
  capbox/.style  ={keypair, fill=ltStage},
  pairkey/.style ={draw=black!45, thick, rounded corners=2pt, fill=white,
                   align=left, inner sep=3.5pt, font=\scriptsize},
  note/.style    ={align=left, font=\scriptsize, inner sep=1pt},
  flow/.style    ={-{Latex[length=2.1mm]}, thick},
  tap/.style     ={-{Latex[length=1.8mm]}, thick, black!55},
  captap/.style  ={-{Latex[length=1.8mm]}, thick, black!55},
  gaparr/.style  ={{Latex[length=1.7mm]}-{Latex[length=1.7mm]}, dashed,
                   black!60, thick},
  capgap/.style  ={{Latex[length=1.7mm]}-{Latex[length=1.7mm]}, dashed,
                   black!60, thick}
]
\fill[accBand] (0.05,1.20) rectangle (18.05,3.88);
\fill[thrBand] (0.05,-1.25) rectangle (18.05,-3.62);
\node[anchor=north west, font=\scriptsize\bfseries, black!70]
  at (0.12,3.83) {ACCURACY AXIS};
\node[anchor=south west, font=\scriptsize\bfseries, black!70]
  at (0.12,-3.56) {THROUGHPUT AXIS};
\node[art, text width=22mm]  (tm)   at (2.55,0)   {Trained model\\[1pt]
  \figsub{raw graph, weights}};
\node[band, text width=34mm] (pack) at (6.30,0)   {\bfseries PACKAGING\\[2pt]
  \figsub{1. architecture transform\\ 2. weight processing\\
   3. lowering, compilation\\ 4. artifact packing\\ 5. register, commit}\\[2pt]
  \figsub{no step is lossless}};
\node[art, text width=30mm]  (pa)   at (10.45,0)  {Packaged artifact on an\\
  inference server};
\node[band, text width=18mm] (roll) at (13.70,0)  {\bfseries ROLLOUT\\[2pt]
  \figsub{traffic and policy\\ configuration}};
\node[art, text width=20mm]  (live) at (16.35,0)  {Live scoring\\[1pt]
  \figsub{real requests, labels}};
\foreach \a/\b in {tm/pack, pack/pa, pa/roll, roll/live}
  \draw[flow] (\a) -- (\b);
\node[acc, text width=22mm]     (cp) at (2.55,2.12)  {CP\\[1pt]
  \mdseries training\\ \mdseries checkpoint eval};
\node[accpair, text width=22mm] (se) at (9.90,2.12)  {SE~\figpair\\[1pt]
  \mdseries serving eval};
\node[accout, text width=22mm]  (qe) at (16.35,2.12) {QE\\[1pt]
  \mdseries online quality eval};
\draw[tap] (tm.north)   -- (cp.south);
\draw[tap] (9.90,0.55)  -- (se.south);
\draw[tap] (live.north) -- (qe.south);
\draw[gaparr] (cp.east) -- node[below, align=center, inner sep=3pt]
  {\bfseries packaging gap\\ CP vs.\ SE} (se.west);
\draw[gaparr] (se.east) -- node[below, align=center, inner sep=3pt]
  {\bfseries rollout gap\\ SE vs.\ QE} (qe.west);
\node[note, text width=32mm, anchor=south west] at (0.95,2.76)
  {\textcolor{black!70}{$\checkmark$}~trained-model quality\\
   \textcolor{black}{$\times$}~packaging: none exists yet};
\node[note, text width=34mm, anchor=south west] at (8.25,2.76)
  {\textcolor{black!70}{$\checkmark$}~packaging, serving numerics\\
   \textcolor{black}{$\times$}~live traffic, rollout, load};
\node[note, text width=32mm, anchor=south west] at (14.75,2.76)
  {\textcolor{black!70}{$\checkmark$}~quality on live traffic\\
   \textcolor{black}{$\times$}~which band moved it};
\node[capbox, text width=22mm] (lt) at (11.20,-1.95) {LT~\figpair\\[1pt]
  \mdseries load test};
\draw[captap] (11.20,-0.55) -- (lt.north);
\node[art, text width=26mm, fill=white, draw=black!45] (obs) at (16.35,-1.95)
  {observed steady-state\\ throughput after release};
\draw[flow, black!45] (16.35,-0.55) -- (obs.north);
\draw[capgap] (lt.east) -- node[below, align=center, inner sep=3pt]
  {\bfseries throughput gap\\ LT vs.\ observed} (obs.west);
\node[note, text width=56mm, anchor=north west] at (5.90,-2.45)
  {\textcolor{black!70}{$\checkmark$}~throughput ceiling, tail latency under an
   SLO\\
   \textcolor{black}{$\times$}~accuracy, and interference from co-tenancy};
\node[pairkey, anchor=north west, text width=52mm] at (0.30,-1.55)
  {\figpair~\textbf{the change-impact pair.} SE and LT read the \emph{same}
   pre-release artifact, one per axis, before any user is exposed.};
\draw[dashed, black!40, thick] (12.42,-3.57) -- (12.42,3.83);
\node[font=\scriptsize\itshape, black!72, anchor=north east]
  at (12.32,-3.10) {before release: no user exposure};
\node[font=\scriptsize\itshape, black!72, anchor=north west]
  at (12.52,-3.10) {after release};
\end{tikzpicture}}
\caption{The lifecycle both axes observe. Accuracy is measurable at three points above it, sustainable throughput at one below, both reading the same pre-release artifact. SE and LT --- darkest fill, heavy rule, shared marker --- are the pair the framework compares; QE is out of scope.}
\label{fig:pipeline}
\end{figure*}

The objective of this section is to trace where a change enters the deployment lifecycle, identify where its impact can be measured, and show why no single measurement point is sufficient. Figure~\ref{fig:pipeline} illustrates this lifecycle for a single model artifact, with accuracy measurements above the lifecycle, throughput measurements below it, and a vertical line release boundary separating pre-release evaluation from deployment. Three of the four measurement points (CP, SE, LT, QE) occur before release.

%
%
%

\subsection{Where a change enters}\label{sec:lifecycle:changes}

Training produces a \emph{snapshot}, an immutable registered version of the model's parameters and graph that can be evaluated only within the training process. \emph{Packaging} transforms the snapshot into a loadable serving artifact. We treat the packaging steps as a single stage because our measurements cannot isolate their individual effects. At release, \emph{rollout} determines how traffic and serving policies route requests to the deployed artifact. \emph{Refresh} begins a new training cycle, producing a new snapshot and repeating packaging.

Changes can therefore enter the deployment lifecycle in four ways: a new snapshot, a change in packaging, a change in serving configuration, or a change in rollout policy. Only a new snapshot changes what was trained. The other three can change serving behavior without changing the trained model. Consequently, impact analysis must consider all four sources rather than relying on the training record alone.

\textbf{Packaging stage} itself proceeds in the five steps shown inside the packaging stage of Figure~\ref{fig:pipeline}. The computation graph is first \emph{transformed} into the architecture the serving runtime expects, which may redistribute layers across hosts. Its \emph{weights are then processed}, for example quantized or sparsified. The graph is \emph{lowered and compiled} to accelerator-specific kernels. The result is \emph{packed} into a single loadable artifact, and that artifact is \emph{registered and committed} under a version a server can fetch. No step in this sequence is guaranteed to preserve the model's numerical behavior exactly, which is why the packaged artifact, and not the snapshot, is the subject an impact analysis has to measure.

\subsection{Measurement Stages}\label{sec:lifecycle:points}

\hl{The four stages differ in what they can observe. \CP measures the model before packaging and so cannot see packaging effects; \SE measures the packaged artifact on the serving stack but not rollout or live traffic; \QE observes live behaviour but only after deployment and confounded by release drift, so we do not use it for pre-release analysis. Throughput is measured only at \LT, on isolated hardware, which excludes interference from co-located workloads.}

These limitations define when measurements can be compared. Differences between adjacent stages indicate the effects of intervening changes only when both measurements assess the same underlying behavior. We call these differences the \hl{\emph{packaging gap}} (\CP\ to \SE), \hl{\emph{the rollout gap}} (\SE\ to \QE), and \hl{\emph{the throughput gap}} (\LT\ to the sustainable post-deployment rate). Determining whether these differences are attributable to the intervening change is central to the framework.

Moreover, evaluating either factor alone introduces two blind spots. Measurements may be unreliable because results reflect evaluation configuration rather than model changes, or impacts on the other factor may go undetected. A change may preserve accuracy but reduce throughput enough to violate an SLO, or preserve throughput while degrading accuracy. Thus, \SE\ evaluates accuracy on the packaged artifact under serving conditions, while \LT\ measures its latency and throughput under controlled load. Neither substitutes for the other, as the two factors do not move together closely enough for one to serve as a reliable proxy for the other.


\section{The Change Impact Analysis Framework}\label{sec:framework}

\begin{figure*}[t]
\centering
\def\figsub#1{{\itshape\color{black!88}#1}}
\def\fwuniq{{\footnotesize$\bigstar$}}
\resizebox{\linewidth}{!}{%
\begin{tikzpicture}[
  font=\scriptsize,
  comp/.style     ={draw=black!60, thick, rounded corners=2pt, align=center,
                    inner sep=3pt},
  shared/.style   ={comp, fill=transformStage},
  perfactor/.style={comp, fill=cpStage},
  selane/.style   ={comp, draw=black, line width=1.1pt, fill=seStage},
  ltlane/.style   ={comp, draw=black, line width=1.1pt, fill=ltStage},
  ext/.style      ={draw=black!50, thick, densely dashed, rounded corners=2pt,
                    align=center, fill=white, inner sep=3pt},
  hoff/.style     ={align=center, fill=white, inner sep=2pt},
  side/.style     ={align=left,  inner sep=1pt, font=\scriptsize\itshape,
                    text=black!72},
  sider/.style    ={align=right, inner sep=1pt, font=\scriptsize\itshape,
                    text=black!72},
  flow/.style     ={-{Latex[length=2.1mm]}, thick},
  rail/.style     ={thick, black!55},
  note/.style     ={align=left, inner sep=1pt}
]
\fill[accBand] (2.85,3.35) rectangle (19.05,4.80);
\fill[thrBand] (2.85,0.45) rectangle (19.05,1.90);
\node[note, anchor=north west, text width=48mm, font=\scriptsize\bfseries]
  at (3.00,4.72) {ACCURACY FACTOR --- SERVING EVAL (SE\,\fwuniq)\\
  \mdseries\figsub{two components, unique to this path}};
\node[note, anchor=north west, text width=48mm, font=\scriptsize\bfseries]
  at (3.00,1.82) {THROUGHPUT FACTOR --- LOAD TEST (LT\,\fwuniq)\\
  \mdseries\figsub{two components, unique to this path}};

\node[ext, text width=22mm] (in) at (1.45,3.90)
  {\textbf{test record}\\[1pt]
   \figsub{model, snapshot, packaging revision, serving spec}};

\node[shared, text width=23mm] (c1) at (3.85,2.65)
  {\textbf{1 Change}\\ \textbf{identification}\\[1pt]
   \figsub{shared identically}};
\node[hoff, text width=21mm]   (h12) at (6.45,2.65)
  {\emph{subject}: artifact pair, subject key, change kind};
\node[shared, text width=21mm] (c2) at (9.00,2.65)
  {\textbf{2 Provisioning}\\[1pt]
   \figsub{shared identically}};
\node[hoff, text width=18mm]   (h23) at (11.35,2.65)
  {\emph{a running inference server}};
\draw[flow] (in) |- (c1);
\draw[flow] (c1) -- (h12);
\draw[flow] (h12) -- (c2);
\draw[flow] (c2) -- (h23);

\node[selane, text width=23mm] (s3) at (13.95,4.075)
  {\textbf{3 Workload}\\ \textbf{construction}\\[1pt] \figsub{SE only}~\fwuniq};
\node[hoff, text width=10mm]   (s34) at (16.00,4.075)
  {\emph{labelled}\\ \emph{records}};
\node[selane, text width=17mm] (s4) at (17.95,4.075)
  {\textbf{4 Measure-}\\ \textbf{ment}\\[1pt] \figsub{SE only}~\fwuniq};
\node[ltlane, text width=23mm] (t3) at (13.95,1.175)
  {\textbf{3 Workload}\\ \textbf{construction}\\[1pt] \figsub{LT only}~\fwuniq};
\node[hoff, text width=10mm]   (t34) at (16.00,1.175)
  {\emph{recorded}\\ \emph{traffic}};
\node[ltlane, text width=17mm] (t4) at (17.95,1.175)
  {\textbf{4 Measure-}\\ \textbf{ment}\\[1pt] \figsub{LT only}~\fwuniq};
\draw[flow] (h23) -- (s3);
\draw[flow] (h23) -- (t3);
\draw[flow] (s3) -- (s34);
\draw[flow] (s34) -- (s4);
\draw[flow] (t3) -- (t34);
\draw[flow] (t34) -- (t4);

\draw[flow] (c2.north) |- ($(s4.north)+(0,0.35)$) -| (s4.north);
\draw[flow] (c2.south) |- ($(t4.south)+(0,-0.35)$) -| (t4.south);
\node[side, anchor=north west, text width=26mm] at (9.12,4.02)
  {and its allocation and container settings, on both paths};

\draw[rail] (s4.east) -- (19.05,4.075);
\draw[rail] (t4.east) -- (19.05,1.175);
\draw[flow] (19.05,4.075) -- (19.05,0.18);
\node[sider, anchor=east, text width=30mm] at (18.95,2.65)
  {one record per run: the value with its configuration};

\draw[draw=black!55, thick, rounded corners=2pt, fill=artStage]
  (0.19,-0.35) rectangle (19.15,0.15);
\node[note, anchor=west, text width=187mm] at (0.32,-0.10)
  {\textbf{Record stream.} One record per component, keyed by
   \mbox{(model, snapshot)} and the configuration vector --- the key that joins
   the two factors.};

\node[perfactor, text width=22mm] (c5) at (2.55,-1.55)
  {\textbf{5 Admissibility}\\[1pt] \figsub{shared in form, per factor}};
\node[hoff, text width=17mm]      (h56) at (4.90,-1.55)
  {\emph{the admissible subset}};
\node[perfactor, text width=22mm] (c6) at (7.35,-1.55)
  {\textbf{6 Floor}\\ \textbf{estimation}\\[1pt]
   \figsub{shared in form, per factor}};
\node[hoff, text width=15mm]      (h67) at (9.75,-1.55)
  {\emph{the band,}\\ \emph{per unit}};
\node[perfactor, text width=30mm] (c7) at (12.60,-1.55)
  {\textbf{7 Attribution and comparison}\\[1pt]
   \figsub{shared in form, per factor}};
\node[ext, text width=34mm]       (out) at (16.85,-1.55)
  {\textbf{one impact statement per factor, or a refusal}\\[1pt]
   \figsub{the assessment is the pair, never a scalar}};
\draw[flow] (2.55,-0.35) -- (c5.north);
\draw[flow] (7.35,-0.35) -- (c6.north);
\node[sider, anchor=north east, text width=24mm] at (2.42,-0.42)
  {raw factor records};
\node[sider, anchor=north east, text width=36mm] at (7.22,-0.42)
  {repeat records with no change};
\draw[flow] (c5)  -- (h56);
\draw[flow] (h56) -- (c6);
\draw[flow] (c6)  -- (h67);
\draw[flow] (h67) -- (c7);
\draw[flow] (c7)  -- (out);
\draw[flow] (c5.south) |- (7.30,-2.60) -| ($(c7.south)+(-0.80,0)$);
\node[hoff, text width=66mm] at (6.30,-2.60)
  {\emph{admissible values, with their configuration vectors}};
\draw[flow] (c1.south) |- (0.05,2.00) -- (0.05,-3.05)
            -| ($(c7.south)+(0.80,0)$);
\node[hoff, text width=22mm] at (11.30,-3.05) {\emph{the same subject key}};
\end{tikzpicture}}
\caption{The framework, component by component. Each labelled node on an arrow is
the record handed off, which is one component's output and the next one's input.
Change identification and provisioning are shared identically; admissibility,
floor estimation and attribution are shared in form and instantiated per factor;
workload construction and measurement (\,$\bigstar$\,) belong to one path only.}
\label{fig:framework}
\end{figure*}
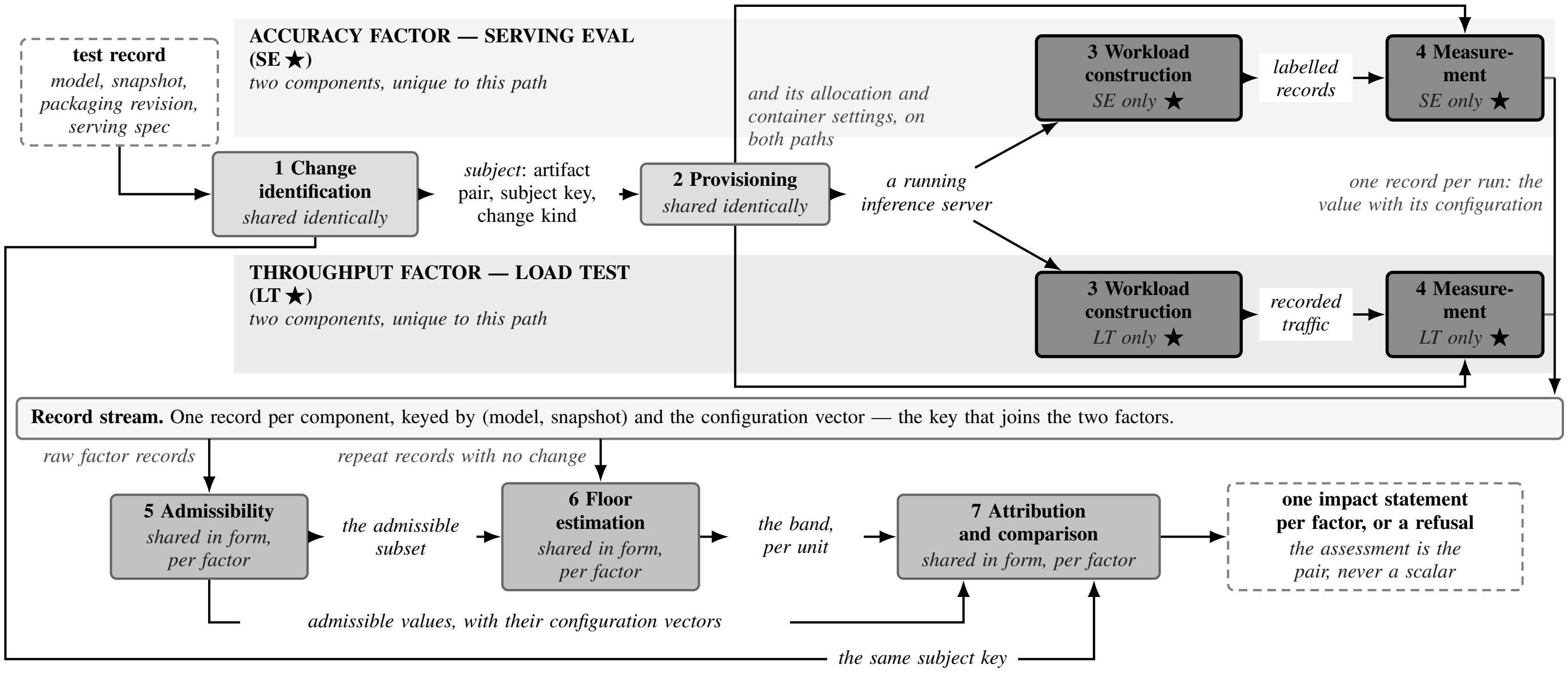

This section presents the Change Impact Analysis (CIA) framework, its seven components, and how they work together to determine whether a model change affects accuracy or throughput. Each component has a specific purpose, defined inputs and outputs, and a clear handoff to the next stage. Figure~\ref{fig:framework} shows the complete architecture.

\subsection{Framework Components}\label{sec:framework:components}

The framework consists of seven components. \hl{The first four produce a controlled measurement, the next two validate and calibrate it, and the final component determines whether an observed difference can be attributed to the change.}

\begin{enumerate}[leftmargin=*,nosep]

\item \textbf{Change identification.} \emph{Purpose: define exactly what changed and what is being compared.} It consumes a \emph{test record} containing the model identifier, snapshot identifier, packaging revision, and serving specification. We call it a test record rather than a change record because it is a request to measure, not the engineering change itself: the change is whatever differs between the two test records being compared. It produces a \emph{subject} consisting of the two artifacts being compared, a \mbox{(model, snapshot)} subject key, and the change type defined in Section~\ref{sec:lifecycle:changes}. The subject key is passed to all downstream components to ensure that measurements are associated with the same comparison.

\item \textbf{Provisioning.} \emph{Purpose: evaluate the artifact in the serving environment before release.} It consumes the subject's registered artifact and serving specification and produces a running inference server using the deployment's serving stack, including its resolved allocation and container configuration. The resulting endpoint is passed to workload construction, while the resolved settings are recorded for measurement attribution.

\item \textbf{Workload construction.} \emph{Purpose: generate the inputs under which the artifact is evaluated.} It consumes a workload specification and the provisioned endpoint and produces a request stream and its workload configuration. For accuracy, the specification defines the evaluation dataset, data window, sampling rate, and seed, and the stream contains labelled records. For throughput, it defines the request source and offered rate, and the stream replays recorded traffic in an open-loop manner.

\item \textbf{Measurement.} \emph{Purpose: convert the server's responses into a factor-specific measurement with its experimental context.} It consumes the request stream and server responses and produces one record per run containing the factor value, complete configuration vector, and subject key. For accuracy, a run produces a set of task-level metric values rather than a single score. The median run contains 374 metric values across 33 tasks, with the largest run containing 2{,}486 values across 201 tasks; non-finite values are retained as health signals.
For throughput, measurement determines the highest offered rate (i.e., Query Per Second (QPS)) that the artifact sustains while the health assessor considers the server healthy.

\item \textbf{Admissibility.} \emph{Purpose: ensure that only valid measurements enter the analysis.} It consumes raw factor records and removes measurements that cannot provide reliable evidence, recording the reason for each exclusion. 

The judgment is about whether a value can be read at all, not whether it is favorable. For throughput, results must be non-empty, and throughput results are admissible only when obtained during a healthy serving window. Results from the warmup period are inadmissible because the artifact is still loading and is not yet ready to serve requests. On the accuracy factor, a record is inadmissible when a task's score is non-finite, empty, or of the wrong dimension, leaving no valid number to compare, or when the score fails to provide useful predictive information, such as a normalized entropy (\NE) at or above 1 or an \hl{area under the ROC curve (AUC)} at or below $0.5$. A record remains when the score is merely poor, because a poor but readable score is precisely what impact analysis needs to detect. \hl{A value beyond these bounds is not discarded as uninteresting: an \NE at or above 1 means the prediction is no better than the base rate, which may signal a severe regression as readily as a broken measurement, and the value alone cannot separate the two. Such records are therefore emitted as a distinct inadmissible class carrying the triggering rule, counted and reported alongside every result that excludes them (Section~\mbox{\ref{sec:design:admissibility}}), and raised for engineering triage. They are withheld only from effect-size estimation, where an unreadable magnitude would distort the median. The residual risk is that a real regression is triaged as a measurement defect, which needs evidence beyond the metric value to resolve.} Only admissible records proceed to effect-size estimation, so a completed evaluation is not necessarily a readable one.

\item \textbf{Floor estimation.} \emph{Purpose: quantify the natural variation of each factor when the model does not change.} It consumes admissible repeated measurements of an unchanged subject under identical configuration settings and produces a \emph{variation band} for each factor and unit. This band represents the expected measurement variation without a model change and provides the baseline against which observed differences are evaluated.

\item \textbf{Attribution and comparison.} \emph{Purpose: determine whether an observed difference is attributable to the intended change and large enough to constitute an impact.} It consumes two admissible measurements for the same subject, their configuration vectors, and the corresponding variation band. It emits one \emph{change impact record} per factor, described below. The component declines to attribute when relevant configuration axes differ between the two measurements or when the inputs are drawn from different distributions. Otherwise it compares the observed difference with the variation band to determine whether the change is material.

\end{enumerate}

\noindent\textbf{The change impact record.} The framework's output is not a verdict but a record, and a refusal is one of its legal states rather than a missing result. Each record names its subject, the factor it concerns, and a \emph{status}: \texttt{impact} when the difference is attributable and exceeds the band, \texttt{no\_impact} when it is attributable and within the band, and \texttt{denied} when the comparison could not be made at all. A denial carries a machine-readable reason and the evidence for it, so the analysis reports why it declined instead of returning a number it cannot support:

\par\smallskip\noindent
\begin{lrbox}{\findingbox}%
  \begin{minipage}{\dimexpr\linewidth-2\fboxsep\relax}\smallskip
\begin{footnotesize}
\begin{verbatim}
{ "subject": {"model": "m-1", "snapshot": "s-7"},
  "change_kind": "trained_model_refresh",
  "factor": "accuracy",
  "status": "denied",
  "reason": "configuration_mismatch",
  "evidence": {"mismatched_axes": ["eval_ts"]} }
\end{verbatim}
\end{footnotesize}
  \smallskip\end{minipage}%
\end{lrbox}%
\noindent\colorbox{black!6}{\usebox{\findingbox}}\par\smallskip

\noindent Had the two runs agreed on that axis, the same record would instead
read \texttt{"status": "impact"} with an \texttt{"evidence"} block holding the
observed shift and the band it was compared against. The framework emits one such record per factor, and the pair forms the change impact assessment for a subject.

\subsection{Components Communication Flow}\label{sec:framework:communication}

The components communicate through records rather than direct calls. Each component produces records that downstream components consume. Every record carries two shared fields: the \emph{subject key}, assigned during change identification, and the \emph{configuration vector}, determined by provisioning and workload construction. Together, these fields preserve the identity of the comparison and the conditions under which the measurement was obtained\hl{, and because both paths inherit the subject key before they diverge, their records join directly for the analysis in Section~\mbox{\ref{sec:joint}}}.

\noindent\textbf{The configuration vector preserves measurement context.} \hl{Attribution uses the vector to verify that the compared measurements agree on the relevant axes.} In our implementation, the accuracy path records 16 configuration axes, while the throughput path records workload type, offered rate, hardware allocation, warmup treatment, and time-of-day band. An accuracy-path vector records each axis for that run: for example the dataset, a seven-day evaluation window with its start date, a one-in-ten sampling rate, a fixed seed, a rate ceiling, and the container type. Two runs whose vectors differ only in the window are a single-factor comparison of the window; two runs whose vectors differ in the window \emph{and} the container type support no attribution at all, which is the case the attribution component declines.



\subsection{Evaluation Paths Computation}\label{sec:framework:howcomputed}

Each measurement path produces one of the two factors defined above: serving evaluation (\SE) produces prediction accuracy measurements, while load testing (\LT) produces throughput measurements. Each path is defined by what a run observes and how those observations are reduced to the reported factor value. Implementation details of the underlying instruments are outside the scope of this paper.

\noindent\textbf{Serving evaluation (\SE)—accuracy.} A run provisions the packaged artifact on the serving stack and replays a configured window of labelled records from a named evaluation dataset at a specified sampling rate and seed. The server processes each request, and the measurement component aligns the responses with their labels across consumers and computes one metric value per prediction task. We use \NE throughout and include calibration only when it is defined for both measurements being compared. A run therefore produces a per-task metric surface. The reported difference takes the symmetric relative difference per shared task, the median across tasks per model, then the median across models (Section~\ref{sec:design:stats}); neither run is the reference.

\noindent\textbf{Load testing (\LT)—throughput.} A run provisions the same packaged artifact on isolated hardware and replays recorded traffic in an open-loop manner, preventing slow responses from reducing the request rate. The offered rate is increased while a health assessor evaluates latency and failures over a window that excludes warmup. The run reports the highest offered rate at which the artifact remains healthy. We compare this estimate with the rate the deployment subsequently sustains and report the percentage deviation between the two. The load-testing design and health-assessment mechanism follow the approach described in~\cite{ourecsa2026}.

\hl{The two paths share five of the seven components and differ in exactly two: workload construction and measurement. \SE replays labelled records to produce per-task accuracy, \LT replays recorded traffic to estimate sustained throughput, and every other component is reused unchanged.}








\section{Study Design}\label{sec:design}

This section defines the study population, measurements, admissibility criteria, and supported comparisons. We analyze historical records from two continuously operating evaluation paths. \hl{Two archives accompany the study: plotted renderings of the reported rows, the parity comparison and the joint reading (\mbox{\url{https://doi.org/10.5281/zenodo.23449303}}), and the study context, component definitions, and a worked example  (\mbox{\url{https://doi.org/10.5281/zenodo.25301545}}).} 

\subsection{Study Data and Provenance}\label{sec:design:corpora}

For the \textit{Accuracy} factor, we use an offline snapshot of serving-evaluation records collected over 322 days of continuous operation. For the \textit{Throughput} factor, each observation is a \emph{paired launch} that compares a load-test estimate for an artifact with the rate it later sustains in deployment. Each pair uses a 48-hour window for the load test and a 7-day window to measure the deployed rate. We record these windows and 52 paired launches, but no overall collection period for throughput because its observations are not collected as a continuous stream. The two factors therefore cover different observation periods. Table~\ref{tab:corpus} summarizes both datasets. 
The study evaluates large multi-task models for ranking, retrieval, and recommendation. \hl{Architecture resolves for 19{,}034 of the 24{,}943 evaluations into seven families with highly skewed shares: the two largest cover 87.8\% of resolved evaluations, the remaining five 12.2\%. A run scores a median of 33 prediction tasks (201 at maximum) over up to 7.5 billion records. On raw accuracy, the median \NE is 0.754 across admissible observations and 0.697 after the trustworthiness screen, so the corpus spans a broad quality band rather than only well-performing models; whether high- and low-accuracy models differ in configuration sensitivity is not answerable from these records, because family labels and accuracy levels are not jointly resolvable per comparison. The supplement gives the per-family shares, workload sizes, serving hardware and load generation, the component definitions, a worked example, and the omitted axes.}

Regarding the Provenance, every reported value is derived from a single registry that records its source, exact locator, and whether the value was computed for this study or carried over from an existing result. A single regeneration script reproduces the reported values and exits non-zero if any self-check fails. These checks cover reported values and their provenance, but not the estimator labels recorded in the registry.

\begin{table}[h!]
\centering\scriptsize
\caption{Study corpus for accuracy, throughput, and their joint analysis.}\label{tab:corpus}
\begin{tabular}{@{}llrr@{}}
\toprule
\multicolumn{4}{@{}l}{\textbf{Accuracy factor} --- serving eval, 322-day window} \\
\midrule
\multicolumn{4}{@{}l}{Total evaluations \hfill 24{,}943} \\
\multicolumn{2}{@{}l}{Distinct models / snapshots} & \multicolumn{2}{r}{2{,}664 / 8{,}387} \\
\multicolumn{2}{@{}l}{Per-task observations / metric values} & \multicolumn{2}{r}{548{,}439 / 3.29M} \\
\midrule
\multicolumn{4}{@{}l}{\textbf{Throughput factor} --- load test, paired launches} \\
\midrule
\multicolumn{2}{@{}l}{Models / architecture classes} & \multicolumn{2}{r}{14 / 4} \\
\multicolumn{2}{@{}l}{Paired launch observations}     & \multicolumn{2}{r}{52} \\
\multicolumn{2}{@{}l}{Experiment / reference window}  & \multicolumn{2}{r}{48\,h / 7\,d} \\
\multicolumn{2}{@{}l}{Repeated runs $\times$ models}  & \multicolumn{2}{r}{10 $\times$ 4} \\
\midrule
\multicolumn{4}{@{}l}{\textbf{Both factors, one subject} --- joined on (model, snapshot)} \\
\midrule
\multicolumn{2}{@{}l}{Admissible pairs / models / types} & \multicolumn{2}{r}{95 / 73 / 22} \\
\bottomrule
\end{tabular}
\end{table}

\subsection{Admissibility and Exclusion Criteria}\label{sec:design:admissibility}

\begin{figure}[t]
\centering
\newcommand{\funnelrow}[4]{%
  \ifthenelse{\equal{#1}{0}}{\def\funcol{red!65!black}}{%
    \ifthenelse{\equal{#1}{2}}{\def\funcol{blue!65!black}}{%
                               \def\funcol{black!55}}}%
  \fill[\funcol]
    (-2.00,{1.63-0.180*#1-0.068}) rectangle ({-2.00+5.10*#2},{1.63-0.180*#1+0.068});
  \node[anchor=west, font=\scriptsize, white] at (-1.96,{1.63-0.180*#1}) {#4: #3};
}
\begin{tikzpicture}[font=\scriptsize, x=15mm, y=19mm]
  \input{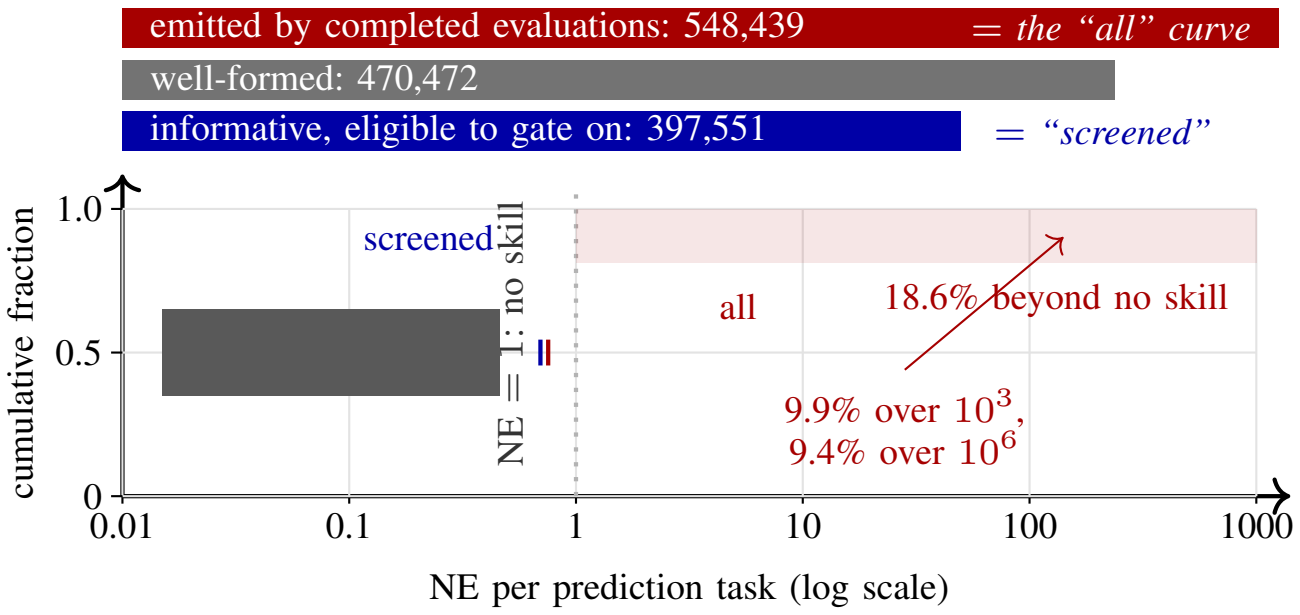}
  \node[anchor=east, font=\scriptsize\itshape, white] at (3.06,1.63)
    {$=$ the ``all'' curve};
  \node[anchor=west, font=\scriptsize\itshape, blue!65!black] at (1.76,1.27)
    {$=$ ``screened''};

  \draw[->,thick] (-2,0) -- (3.15,0);
  \draw[->,thick] (-2,0) -- (-2,1.12);
  \foreach \lx/\lab in {-2/0.01, -1/0.1, 0/1, 1/10, 2/100, 3/1000}{
    \draw[gray!22] (\lx,0) -- (\lx,1);
    \draw (\lx,0) -- (\lx,-0.026) node[below, inner sep=1.5pt] {\lab};
  }
  \foreach \y in {0,0.5,1.0}{
    \draw[gray!22] (-2,\y) -- (3,\y);
    \draw (-2,\y) -- (-2.05,\y) node[left, inner sep=1.5pt] {\y};
  }
  \node[below=3.9mm] at (0.5,0) {\NE\ per prediction task (log scale)};
  \node[rotate=90, anchor=south] at (-2.31,0.5) {cumulative fraction};

  \draw[gray!60, dotted, thick] (0,0) -- (0,1.06);
  \node[gray!40!black, rotate=90, anchor=south west] at (-0.15,0.04)
    {$\NE=1$: no skill};

  \fill[red!65!black, opacity=0.10] (0,0.8143) rectangle (3,1.0);
  \node[red!65!black, anchor=north east] at (2.96,0.806)
    {\NEFRACGTONE\% beyond no skill};

  \draw[very thick, red!65!black]  plot file {figures/ne_all_ecdf.dat};
  \draw[very thick, blue!65!black] plot file {figures/ne_screened_ecdf.dat};
  \node[anchor=east, blue!65!black] at (-0.28,0.90) {screened};
  \node[anchor=west, red!65!black]  at (0.55,0.66)  {all};
  \draw[<-, red!65!black, thin] (2.15,0.902) -- (1.45,0.44)
    node[anchor=north, align=center]
    {\NEFRACGTETHREE\% over $10^{3}$,\\ \NEFRACGTESIX\% over $10^{6}$};

  \draw[red!65!black,  thick] (-0.1226,0.455) -- (-0.1226,0.545);
  \draw[blue!65!black, thick] (-0.1568,0.455) -- (-0.1568,0.545);
  \node[anchor=east, align=right, font=\scriptsize, fill=white, inner sep=1pt,
        black!65] at (-0.33,0.50)
    {medians \NEMEDALL, \NEMEDSCR\\ centre barely moves};
\end{tikzpicture}
\caption{Completing an evaluation does not yield a readable number: \PCTNOTREAD\%
of \OBSTOTAL\ per-task observations are unsafe to read, leaving \OBSINFO. The
screen controls a tail, not a centre: the median moves only \NEMEDALL\ to
\NEMEDSCR.}
\label{fig:screen}
\end{figure}

Admissibility determines whether a measurement is valid and informative enough
to enter the impact analysis. For the \textit{Accuracy} factor, the first gate
checks whether the evaluation output is well formed. An evaluation is rejected
if any score is non-finite, empty, or dimension-mismatched. The second gate
checks whether the measurement is informative, requiring AUC above $0.5$ and \NE\ below $1$. These gates admit 85.8\% and 72.5\% of emitted observations, respectively (Figure~\ref{fig:screen}). Overall, 27.5\% of the 548{,}439 per-task observations are excluded before comparison, keeping 397{,}551 observations.

The exclusion primarily removes extreme or uninformative observations without substantially changing the central tendency. After screening, median \NE\ decreases from 0.754 to 0.697, while median calibration increases from 1.021 to 1.042. Negative scores occur in 13.68\% of completed runs but are retained because they are valid outputs for real-valued prediction tasks. Excluding them would increase the number of disqualified runs from 349 to \hl{2{,}070 out of 13{,}353}.

Calibration cannot be computed for point-mass outputs, which occur in 11.3\% of tasks. We therefore use \NE\ as the primary accuracy measure and include calibration only when it is defined for both measurements being compared.

\begin{figure}[t]
\centering
\newcommand{\ablrow}[5]{%
  \ifthenelse{\equal{#2}{readability}}%
    {\def\barcol{red!65!black}\def\lblw{\bfseries}}%
    {\def\barcol{black!30}\def\lblw{}}%
  \node[anchor=east, font=\scriptsize] at (-0.03,#1) {\lblw #5};
  \fill[\barcol, draw=black!60] (0,{#1-0.30}) rectangle ({#3/\ABLMAX},{#1+0.30});
  \node[anchor=west, font=\scriptsize] at ({#3/\ABLMAX+0.02},#1)
    {#3\%\ \ \textcolor{black!55}{$+$#4}};
}
\begin{tikzpicture}[x=34mm, y=5.0mm, font=\scriptsize]
\input{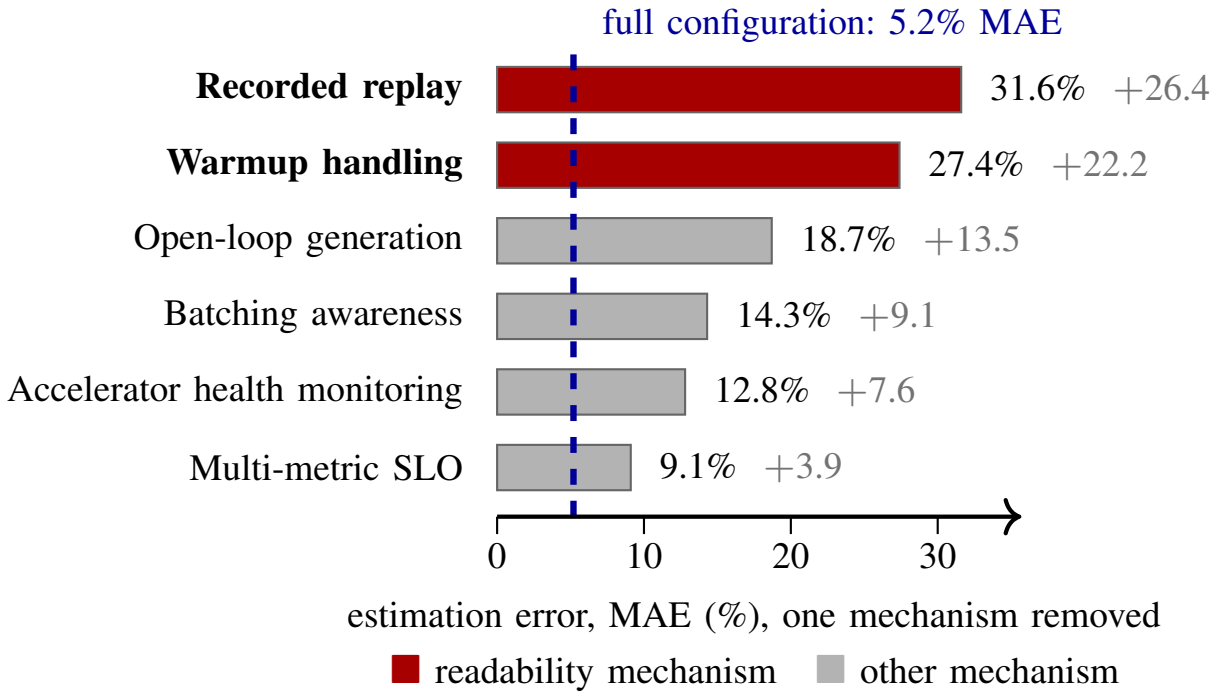}
\draw[blue!60!black, very thick, dashed]
  ({\ABLFULLMAE/\ABLMAX},0.35) -- ({\ABLFULLMAE/\ABLMAX},{\NABL+0.60});
\node[blue!60!black, anchor=south west, align=left, font=\scriptsize]
  at ({\ABLFULLMAE/\ABLMAX+0.02},{\NABL+0.38})
  {full configuration: \ABLFULLMAE\% MAE};
\draw[->, thick] (0,0.35) -- (1.02,0.35);
\foreach \lx in {0,10,20,30}{
  \draw ({\lx/\ABLMAX},0.35) -- ({\lx/\ABLMAX},0.12)
    node[below, inner sep=1.5pt] {\lx};
}
\node[below=4.4mm, align=center] at (0.5,0.35)
  {estimation error, MAE (\%), one mechanism removed};
\node[below=7.9mm, align=center] at (0.5,0.35)
  {\textcolor{red!65!black}{$\blacksquare$}~readability mechanism\quad
   \textcolor{black!30}{$\blacksquare$}~other mechanism};
\end{tikzpicture}
\caption{Throughput-factor ablation of the admissibility mechanisms. The two
\emph{readability} mechanisms dominate; removing either leaves the estimate near
a general-purpose tool's level.}
\label{fig:ablation}
\end{figure}

For the \textit{Throughput} factor, admissibility excludes the warmup period, requires hysteresis in the health assessor, and uses open-loop request
generation~\cite{ourecsa2026}. Figure~\ref{fig:ablation} evaluates the contribution of each rule.

\subsection{Cross-Factor Computation}\label{sec:design:commensurability}


The two factors use different measurement units and statistical estimators. Accuracy
is measured using per-task normalized entropy, whereas throughput is measured as
sustainable request rate. We therefore do not compare their absolute values.
Instead, when examining the relative influence of evaluation conditions, we
compare the magnitude of configuration-driven variation with model-driven
variation within each factor. \hl{For accuracy, this within-factor ratio is
\mbox{$3.49/1.23 = 2.83$} when effects are aggregated at the model level and
\mbox{$13.19/1.59 = 8.30$} when all task-level comparisons are pooled; both are
read directly from the corresponding rows of Table~\mbox{\ref{tab:factors}}. The
throughput analysis yields a within-factor ratio of $2.51$. Dividing the accuracy
ratio by the throughput ratio gives $1.13$ at the model level and $3.31$ pooled,
which is how those two normalised values are to be read: they express how much
more configuration-sensitive accuracy is than throughput, not the within-accuracy
ratio itself.} The pooled value is substantially larger than the model-level value
because the two estimators represent different populations.

\noindent\textbf{Why the model-level estimator.} Task comparisons are grouped by model, so pooling all comparisons gives greater weight to models with more tasks. This imbalance is substantial. The refresh comparison includes \hl{58{,}222} task-level comparisons across 58 models, with one model contributing 74.5\% of all comparisons. For the evaluation-window comparison, the largest contribution is 38.7\%. The pooled estimator therefore represents individual comparisons rather than models. Since our claim concerns model-level effects, we first compute the median for each model and then aggregate across models, giving each model equal weight. We do not attribute the observed concentration to any specific mechanism.

The throughput analysis treats each of its 52 launches as an individual observation, although they involve at most 14 models. Its estimator is therefore more comparable to the pooled accuracy estimator than to the model-level estimator. \hl{We therefore use the pooled normalised value of $3.31$ only for comparison with throughput, while the model-level normalised value of $1.13$ remains our primary cross-factor estimate.} We neither combine the two factors into a single ratio nor interpret their magnitudes as directly comparable.

\subsection{Statistical Methods}\label{sec:design:stats}

Accuracy metrics are right-skewed, and observations are nested within models, so we use non-parametric summaries and perform inference at the model level. For two evaluations with values $a$ and $b$, we measure their difference using the symmetric relative difference $100\,|a-b|/\overline{(a,b)}$, which treats both runs equally without designating either as the reference. We use the same measure for run-to-run variation to make the measurement floor directly comparable with observed effects. The median pairwise floor is 0.112\%, compared with a coefficient of variation of 0.099\%, which summarizes variation across an entire replicate group rather than individual pairs.

We estimate accuracy-factor confidence intervals using a cluster bootstrap over models with 2{,}000 resamples and a fixed seed of 20260817. This preserves the dependence among observations from the same model and avoids pseudo-replication. The residual calibration divergence is an exception because its comparison is defined at the case level, so its interval resamples 2{,}226 qualifying cases. We report the Vargha--Delaney $\Ahat$ as a descriptive effect-size measure~\cite{arcuri2014hitchhiker,vargha2000a12}, without deriving $p$-values from pooled pairwise tests. For throughput, we use intra-class correlation to assess repeatability, Bland--Altman agreement~\cite{giavarina2015bland} to compare estimated and subsequently sustained throughput, and multivariate regression to identify sources of estimation error, with confidence intervals based on 10{,}000 bootstrap resamples. Because accuracy and throughput use different units and estimators, we do not compare their confidence intervals directly. For the cross-factor analysis, we use Spearman's $\rho$ on joined pairs with a bootstrap confidence interval, measuring association without requiring a common measurement scale.

\subsection{Recorded Variables}\label{sec:design:vars}

The accuracy path records one metric per prediction task, most commonly \NE, together with 16 configuration axes. These axes capture dataset and table identity, data window, sampling rate and seed, request rate and count, filtering and score handling, evaluation mode, and container/hardware type.
A \emph{replicate group} consists of records with the same model, snapshot, and configuration settings. A single-factor comparison varies one configuration axis while holding the others fixed, except for trained-model refresh, which varies only the snapshot. The data window is recorded for 98.86\% of eligible evaluations.

The throughput path records architecture class, accelerator generation, workload type, throughput estimate, and percentage deviation. We control model version, hardware allocation, time-of-day band, and warmup treatment because each can affect throughput independently of the change. Cluster load, framework drift, and co-located interference are potential confounds because they may influence throughput and obscure the intended change.



\section{Factor One: Accuracy Impact}\label{sec:accuracy}

The objective of this section is to determine how much of the observed accuracy change is caused by the model change rather than by evaluation configuration, and to quantify the uncertainty of that assessment.

\subsection{Sensitivity to Evaluation Configuration}\label{sec:accuracy:sensitivity}

We select comparisons that differ in exactly one recorded configuration axis
(Section~\ref{sec:design:vars}) and measure the relative \NE\ shift for each prediction task. Table~\ref{tab:factors} reports nine rows: eight of the 16 recorded axes, plus trained-model refresh, which varies the snapshot rather than an axis. The nine fall into three groups relative to the 0.112\% floor observed when nothing changes.

\hl{The eight omitted axes fall into two groups, neither omitted because its effect was small: four are populated on well under one percent of evaluations, so matching on them is vacuous rather than controlled, and four are recorded everywhere but yield no single-axis comparison set large enough to estimate a factor-level effect. The supplement lists all eight.}

\noindent\textbf{Evaluation data.} Evaluation-data filters, data window, and dataset produce the largest configuration effects, with model-level median shifts of 4.58\%, 3.49\%, and 3.28\%, respectively. The data-window effect has
$\Ahat=0.97$. We do not rank these effects against one another because the filter comparison covers only five models and has an effective sample size of 1.8 models. The analysis therefore uses the data-window effect as the primary
evaluation-data comparison because it has sufficient coverage and effective sample size.

\noindent\textbf{Model refresh.} Holding the evaluation configuration fixed and replacing the trained snapshot produces a model-level median shift of 1.23\% across 58 models. Its effective model count is 1.7, and a new snapshot is repackaged before serving, so this comparison captures both retraining and the associated packaging pass.

\noindent\textbf{Serving and workload settings.} Sampling rate, request count, request rate, and serving hardware produce smaller effects, ranging from 0.153\%
to 0.337\%. None reaches three times the 0.112\% floor. The serving-hardware effect is positive in 9 of 17 models, providing no stronger directional evidence than would be expected from a balanced split. Moreover, evaluation mode also produces a small effect within this range, indicating that the observed accuracy variation is not driven by the choice of bulk mode versus non-bulk request processing.


\subsection{Robustness of the Configuration--Model Ordering}\label{sec:accuracy:ordering}

The evaluation-window effect remains larger than the trained-model refresh under both aggregation methods. At the model level, their 95\% cluster-bootstrap intervals are $[1.91,8.08]$ and $[0.83,1.65]$, respectively, so the lower bound of the configuration effect exceeds the upper bound of the model effect.
Using pooled task-level comparisons gives the same ordering, with intervals $[3.85,27.13]$ and $[0.57,1.89]$. That is robustness to a choice rather than two confirmations, since one cluster bootstrap produces both pairs.

The separation is relatively narrow, with a 0.26 percentage-point gap between the closest model-level bounds and a 6.17 point width for the configuration interval. This result supports the observed relative magnitude between the evaluation-window and refresh effects, but does not establish a statistically significant difference between them. The dataset and filter effects have intervals that overlap the refresh effect, so of the three evaluation-data factors the window is the only one for which that holds.


\begin{table}[t]
\centering\scriptsize
\caption{Single-factor \NE\ sensitivity vs. natural-variation floor. Model-level results use medians of model medians; pooled results use all task comparisons. Eff. is Kish effective model count; Sign checks symmetry for $^{*}$ rows. All values are percentages.} \label{tab:factors}
\setlength{\tabcolsep}{2.6pt}
\begin{tabular}{@{}lrrrlrrr@{}}
\toprule
& & & \multicolumn{2}{c}{\textbf{Model-level}} & \textbf{Pooled} & & \\
\cmidrule(lr){4-5}\cmidrule(lr){6-6}
\textbf{Factor varied} & \textbf{Mod.} & \textbf{Eff.} & \textbf{Median} & \textbf{95\% CI} & \textbf{Median} & \textbf{$\Ahat$} & \textbf{Sign} \\
\midrule
Floor (nothing changed) & 45 & 1.6 & 0.112 & $[0.05,\ 0.16]$ & 0.06 & -- & -- \\
Eval.\ data filters     & 5  & 1.8 & 4.584 & $[0.88,\ 16.9]$ & 1.27 & 0.88 & 3/5$^{*}$ \\
Eval.\ data window      & 45 & 4.5 & 3.485 & $[1.91,\ 8.08]$ & 13.19 & 0.97 & 29/45 \\
Eval.\ dataset          & 12 & 4.8 & 3.282 & $[0.48,\ 5.36]$ & 2.68 & 0.89 & 8/12$^{*}$ \\
Trained-model refresh   & 58 & 1.7 & 1.232 & $[0.83,\ 1.65]$ & 1.59 & 0.91 & 22/58 \\
Sampling rate           & 9  & 5.6 & 0.337 & $[0.26,\ 1.01]$ & 0.46 & 0.82 & 4/9 \\
Request count           & 6  & 1.3 & 0.324 & $[0.10,\ 2.69]$ & 0.06 & 0.51 & 2/6 \\
Request rate            & 12 & 8.3 & 0.179 & $[0.09,\ 0.30]$ & 0.25 & 0.72 & 5/12 \\
Serving hardware        & 17 & 4.2 & 0.153 & $[0.07,\ 0.61]$ & 0.23 & 0.70 & 9/17$^{*}$ \\
Bulk evaluation mode    & 2  & 1.9 & 0.034 & $[0.03,\ 0.04]$ & 0.03 & 0.38 & 2/2 \\
\bottomrule
\end{tabular}
\vspace{-0.2cm}
\end{table}

\subsection{Attributing Accuracy Changes to the Model}\label{sec:accuracy:attribution}

Attributing a packaging effect requires comparing the trained model's accuracy with that of its packaged serving artifact under the same labelled data. In practice, the two evaluation paths use different data windows: \CP\ evaluates a lifetime-to-date window several times per day, whereas \SE\ evaluates a window pinned to each case. We therefore apply the data-parity criteria described in Section~\ref{sec:design:vars} and retain only comparisons for which the two evaluations are sufficiently aligned. Before filtering, 110{,}947 task pairs have a label rate on both sides, differing by a median of 15.8\% and 82.2\% at the 90th percentile, with only 7.0\% agreeing within 1\%. After applying the parity criteria, 7{,}571 task pairs remain for attribution, providing a substantially better-matched basis for assessing serving effects; a plotted rendering is archived with the supplementary figures.

The resulting comparison shows why data parity is essential for attribution. Among the qualifying pairs, median calibration divergence decreases from 10.1\% to 1.79\%, a 5.7-fold reduction, with a 95\% confidence interval of $[1.56,2.07]$. The remaining divergence is still above both the pooled calibration floor of 0.077\% and the model-level floor of 0.173\%, indicating that measurable differences can persist even after controlling for data mismatch. We read this residual cautiously rather than as an unbiased packaging effect, since conditioning on label-rate agreement also constrains calibration's denominator, but it is the most directly comparable measure because both paths define it identically. Thus, the impact \hl{framework} emphasizes that meaningful packaging attribution requires data-parity filtering first; without it, observed differences can be dominated by changes in the evaluated population rather than by the serving artifact itself.

\subsection{Natural Accuracy Variation Under No Change}\label{sec:accuracy:floor}

The floor quantifies the accuracy variation that can occur even when neither the model nor its evaluation configuration changes. We apply the same admissibility criteria used throughout the analysis and identify replicate groups containing at least three evaluations that agree on every recorded axis. This yields 72 groups across 45 models and 49{,}250 within-group pairs. The resulting model-level median \NE\ variation is 0.112\%, with a 95\% interval of
$[0.052,0.162]$.

This estimate reflects the repeated evaluations available under unchanged conditions rather than a universal platform constant. The observations are also unevenly distributed: one model accounts for 78.2\% of all pairs, giving
a Kish effective sample size of only 1.6 models despite 45 models being represented. Screening is therefore important to the estimate. Without the admissibility filtering, the 95th percentile of the same dispersion measure increases from 3.30\% to 6.08\%, showing that poorly controlled comparisons can substantially inflate apparent natural variation.

\hl{The tail matters more than the centre: it reaches 1.56\% at the 95th percentile and 6.1\% of model-versus-self comparisons exceed 1\%, which overlaps the effects we seek to detect, so a single fleet-wide threshold cannot serve both ends of this distribution.}

\vspace{-0.3cm}
\finding{Accuracy impact}{Treat the evaluation-data window as part of the subject under test, not
as a background setting. Changing which window is replayed moves \NE\ by a
model-level median 3.49\%, against 1.23\% for refreshing the trained
snapshot, and the two intervals stay disjoint under both estimators. What follows
for practice is a precondition rather than a magnitude: two runs that disagree on
the window support no accuracy attribution at all, so an analysis that compares them
anyway is reporting its own configuration, and the useful output is the refusal.}


\section{Factor Two: Throughput Impact}\label{sec:throughput}

This section is to determine which aspects of the evaluation
drive throughput estimates and to assess how strongly the evidence supports the same configuration--model ordering observed for accuracy.

\subsection{Measuring Throughput}\label{sec:throughput:instrument}

We refer to the quantity computed in Section~\ref{sec:framework:howcomputed} as
\emph{throughput}. The load-testing literature more often calls the same quantity a
\emph{capacity estimate}, and we use the two names interchangeably for one
quantity: the highest request rate the artifact sustains while the health
assessor considers it healthy.

Several choices in the measurement procedure materially affect the estimate. We use open-loop generation to address coordinated omission~\cite{tene2015coordinated}, exclude warmup, and apply hysteresis in the health assessor. With these choices, the estimate is within a median 5.2\% of the rate subsequently sustained by the deployment. Removing warmup exclusion or replacing recorded replay with synthetic requests increases the error by 22.2 and 26.4 percentage points, respectively (Figure~\ref{fig:ablation}). These results establish that the measurement procedure itself is an important source of throughput-estimation error.

\subsection{Configuration Has the Stronger Observed Effect}\label{sec:throughput:ordering}

We next examine which properties explain throughput-estimation error. Across 52 paired launches, workload type has the largest standardized coefficient among the four predictors ($\beta=4.56$, SE $=1.12$), followed by co-location density ($\beta=3.47$). Model size, the model-level predictor, has a smaller coefficient ($\beta=1.82$, SE $=0.43$), while accelerator generation is not significant ($\beta=-1.21$, $p=0.076$). Thus, the strongest observed predictors are properties of the measurement configuration rather than the model itself, consistent with the configuration--model ordering found for accuracy.

The evidence for this ordering is weaker than for accuracy. The coefficient ratio is 2.51, but its delta-method 95\% interval is $[0.83,4.18]$ and includes 1, so the ratio alone does not establish a configuration effect larger than the model effect. 
\hl{Two limits bound what this analysis supports, and we therefore label the throughput findings exploratory. First, the 52 launches are not independent: they cover at most 14 models, a mean of 3.71 launches each, and the regression treats each launch as one observation without clustering, so its standard errors are optimistic; the cluster count is too small for a dependable clustered or mixed-effects re-estimate. Second, the dependent variable differs from the accuracy analysis: here it is the \emph{error} of a throughput estimate against the rate later sustained, not a difference between two model measurements. This analysis therefore shows that configuration dominates how accurately throughput can be \emph{estimated}; it does not independently replicate the ordering established for accuracy, and we treat it as corroborating context rather than confirmation.}
The coefficient difference is 2.74 (SE $=1.20$, $z=2.28$), but this contrast comes from an unclustered fit and the available record does not show how the 52 launches are distributed across the 14 models. We therefore treat the coefficient contrast as corroborating evidence rather than as an independent statistical confirmation. In summary, throughput supports the same ordering as accuracy, but with weaker evidence: the ordering is established by interval separation for accuracy and only corroborated by the throughput analysis.

\subsection{Attribution and the Floor on This Factor}\label{sec:throughput:floor}

Throughput attribution requires the offered load to represent the traffic that the deployment is expected to serve. This requirement is consequential, such that synthetic requests can produce estimation errors of up to 30\% under feature distribution mismatch, compared with 2--6\% when recorded traffic is replayed. \hl{Recorded replay is the largest single improvement on this factor and warmup exclusion the second, as the ablation above shows; a stability mechanism addresses a different failure mode, preventing one anomalous window from reading as saturation and cutting false alarms by 40\%.} Attribution therefore depends not only on the model under test but on whether the measurement reproduces the deployment's workload and operating conditions.

The throughput natural-variation floor behaves differently from the accuracy floor. \hl{Ten repeated runs across four models, one per architecture class, are highly repeatable: intra-class correlation (ICC) 0.96 and coefficient of variation (CV) 2.9\%, against targets of ICC $>0.90$ and CV $<5\%$. Across accelerator generations ICC stays at 0.90, but a systematic $+4.9\%$ bias appears, so the difference is consistent rather than random noise.} A hardware-specific correction accounts for this directional difference, while time-of-day variation is small at 1.3\% and not significant ($p=0.28$).

These results also explain why a single fleet-wide threshold is inappropriate for throughput, but for a different reason than for accuracy. The throughput variation is relatively well behaved within a hardware generation, yet the cross-hardware difference is systematic rather than random. A single bound would therefore either be too strict for one accelerator generation or too loose for another. The $+4.9\%$ cross-hardware bias is only 1.7 times the 2.9\% same-hardware repeatability floor, making it comparable in magnitude to natural variation while remaining directional. A hardware-specific correction is therefore more appropriate than treating the difference as a universal noise bound.

\vspace{-0.3cm}
\finding{Throughput impact}{On throughput, control the measurement harness before interrogating the
model. Workload realism carries the largest standardized coefficient of the four
predictors of estimation error and model size does not, so replaying recorded traffic
is a precondition for reading a rate change as a property of the artifact rather than
of the generator. Take the ordering as corroborating the accuracy result and not as a
second proof of it: the ratio's delta-method interval $[0.83, 4.18]$ includes one,
and the fit is un-clustered with a nesting we cannot assess, so what transfers to
another deployment is the practice, not the coefficient.}


\section{Joint Analysis: The Two Factors Together}\label{sec:joint}

The two factors capture different dimensions of change impact: accuracy measures the effect on the quality of the model's predictions, while throughput measures the effect on the request rate the deployment sustains. This section examines whether one factor can be used to predict the other. If so, measuring both would be redundant; if not, they should remain separate measurements.

\subsection{The Joined Corpus}\label{sec:joint:corpus}

Both evaluation paths identify results by \mbox{(model, snapshot)} (Detailed above in Section~\ref{sec:framework:communication}), allowing their records to be joined directly. Over the full dataset window, we first identify 107 \mbox{(model, snapshot)}
pairs that appear in both factors. We then apply the same admissibility principle used throughout the analysis: an accuracy value must be informative (strictly inside $(0,1)$), and the achieved request rate must be at least 100
queries per second. This screening removes 12 pairs and leaves 95 admissible pairs spanning 73 models.

The intersection is smaller than either factor's own corpus because the two measurements serve different operational purposes: accuracy evaluations commonly follow retraining, while load tests investigate throughput or hardware behaviour. For context, the accuracy corpus holds 644 real-snapshot pairs across 355 models, the throughput corpus 31{,}240 pairs across 7{,}900 models in the sampled window. The joint corpus therefore represents cases where both measurements existed for the same model and snapshot, not a random subset of either factor.

The joined observations also vary enough to test an association. Accuracy has a median \NE\ of 0.6852 with an interquartile range of $[0.6299,0.7410]$, while achieved throughput has a median of 2{,}345 queries
per second with an interquartile range of $[1{,}178,5{,}164]$. The sample therefore varies substantially in both dimensions rather than clustering at one operating point.

\subsection{The Two Factors Do Not Predict Each Other}\label{sec:joint:association}

Across the 95 admissible pairs, Spearman's $\rho$ rank correlation between the accuracy value and achieved throughput is $\rho=+0.1748$, with a 95\% bootstrap interval of $[-0.0277,+0.3636]$. Because the interval includes zero,
the analysis does not establish a monotone association between the two factors. 
This does not demonstrate statistical independence: the point estimate is positive and the sample is only 95 pairs across 73 models, so a moderate association could remain undetected. The evidence is insufficient to use either factor as a predictor of the other.

The practical implication is more important for the framework. If accuracy changes reliably predicted throughput changes, one measurement could serve as a proxy for the other. The joined corpus provides no such evidence, so accuracy and throughput should be treated as \emph{separate dimensions of change impact}, each requiring its own measurement. \hl{One limit bounds this claim. The correlation is computed between the accuracy \emph{level} and the throughput \emph{level} of the same model and snapshot, not between a change in one and a change in the other, which is what change impact analysis ultimately needs; the joined corpus holds too few before-and-after pairs to compute the latter. The result therefore supports the weaker statement: a model's accuracy does not tell you its sustained throughput, so the two cannot be collapsed into one measurement. Whether an accuracy change predicts a throughput change is left open, and a paired joint corpus would be needed to settle it.} Finally, the analysis uses rank correlation rather than a ratio because the two factors measure fundamentally different quantities and have no common unit. The relevant question is therefore whether they tend to move together, not how large one is relative to the other.

\vspace{-0.3cm}
\finding{Joint impact}{Measure both factors on the same subject, and let neither stand in for
the other. Spearman's $\rho$ between them is $+0.1748$ with a $95\%$ interval that
includes zero, so no monotone association is established at this sample size --- a
failure to establish one, not a demonstration of independence. Both readings have the
same operational consequence, that an impact assessment is a pair of per-factor
statements and not a score, so bind the subject key upstream of the split, before
either measurement runs: a key assigned afterwards cannot join records that already
exist.}

\section{Discussion}\label{sec:discussion}

Our findings inform trustworthy analysis, materiality thresholds, and extensibility.

\noindent\textbf{Principles for Trustworthy Change-Impact Analysis.}\label{sec:discussion:lessons}
A trustworthy change-impact analysis must distinguish measurement variation from the effects of the intended change. This requires preserving configuration and subject identity, verifying input parity, and comparing measurements at consistent aggregation levels. When these conditions fail, the framework should report a non-attributable result rather than a misleading change estimate. Accuracy and throughput must be measured independently, as neither proxies the other, and further factors can be added by supplying their own metrics, admissibility criteria, and variation models.


\noindent\textbf{Establishing Trustworthy Materiality Thresholds.}\label{sec:discussion:thresholds}
\hl{Derive materiality thresholds from repeated measurements under unchanged conditions, and report the effective sample size and variation distribution with the estimate. A single fleet-wide threshold suits neither factor here, so maintain baselines at the finest supported unit, separate random variation from systematic shifts, and re-estimate as conditions evolve. These are evidence-based decision criteria, not universal constants.}

\noindent\textbf{Threats to Validity.}\label{sec:threats}
\hl{We address the four standard dimensions in turn.} \noindent\textit{Internal Validity.}\label{sec:threats:internal}
The accuracy analysis concentrates in a few models with uneven contributions, limiting generalizability. Sparse configuration levels weaken confounder control, and placeholder snapshot identifiers can invalidate matching, so we exclude them. Unrecorded factors and residual non-determinism may inflate the natural-variation floor, whereas systematic differences in re-evaluated snapshots may underestimate it.
\noindent\textit{Construct Validity.}
Both factors capture only part of their concepts: accuracy through per-task \NE, throughput as sustained not peak rate. Admissibility may exclude legitimate low-frequency tasks, and opaque categorical levels limit interpretation. With release outcomes unavailable, the framework assesses measurement impact, not decision quality.
\noindent\textit{Conclusion Validity.}
Because observations nest within models, accuracy inference is aggregated at the model level, and factor rankings use descriptive interval comparisons rather than significance tests. Limited joint samples admit moderate associations, so no observed association does not establish independence. \hl{Throughput results use an unclustered fit and are exploratory.} Findings indicate relative effects, not precise population estimates.
\noindent\textit{External Validity.}
The data come from one organization and predominantly ranking and recommendation workloads. Accuracy and throughput corpora differ in coverage, and the joint analysis includes only subjects with both measurements. The framework is therefore best viewed as a transferable methodology, not a source of universal thresholds.

\section{Conclusion}\label{sec:conclusion}

This paper presents a change-impact analysis framework for deployed ML models across two complementary factors, accuracy and throughput. It defines seven components, five shared by both evaluation paths, letting organizations add a second factor without rebuilding the analysis.

Applying it to large-scale serving-evaluation and load-test data yields three requirements. First, configuration differences can distort measured impact, so every result must retain its configuration and attribution be withheld when relevant conditions differ. Second, accuracy and throughput are too weakly correlated to proxy each other; both must be assessed on the same subject. Third, materiality requires factor-specific thresholds, because accuracy exhibits heavy-tailed variation while throughput exhibits systematic hardware-dependent offsets; thresholds must reflect variation at the finest measurable unit and carry their repeat history.

Future work will extend it to generative models\hl{ and validate it against recorded release decisions}.
\\
\\
\noindent\textbf{Acknowledgement.} We acknowledge Engineering Director \textit{Scott Batura} for the support and strategic direction throughout this work.

\label{page:bibstart}
\bibliographystyle{IEEEtran}
\bibliography{references}

\end{document}